\documentclass[conference]{IEEEtran}
\IEEEoverridecommandlockouts
\usepackage{cite}
\usepackage{amsmath,amssymb,amsfonts}
\usepackage{graphicx}
\usepackage{textcomp}
\usepackage{xcolor}
\usepackage{array}
\usepackage{booktabs}
\newcolumntype{L}[1]{>{\raggedright\arraybackslash}p{#1}}
\usepackage{multirow}
\usepackage{url}
\usepackage[colorlinks=true,citecolor=blue!60!black,linkcolor=blue!60!black,urlcolor=blue!60!black]{hyperref}
\graphicspath{{figures/}}
\usepackage{etoolbox}
\apptocmd{\thebibliography}{\interlinepenalty=10000\relax}{}{} 

\newcommand{\cdit}{Control DiT}
\newcommand{\ragevla}{RageVLA\,2.0}
\newcommand{\parhead}[1]{\textit{#1:}}
\newcommand{\resTotal}{1{,}842}
\newcommand{\resPct}{74.9}
\newcommand{\resMargin}{12.4}
\newcommand{\resRel}{19.8}
\newcommand{\resGenMean}{73.7}

\newcommand{\resPS}{83.5}

\newcommand{\resTone}{79.6}
\newcommand{\resTtwo}{74.8}
\newcommand{\resTthree}{74.6}
\newcommand{\resTfour}{72.6}
\newcommand{\resTsix}{72.8}
\newcommand{\resGenBest}{57.2}

\newcommand{\resNoRecPct}{70.3}
\newcommand{\qwTotal}{1{,}534}
\newcommand{\qwPct}{62.4}

\newcommand{\qwWithoutPct}{59.0}

\newcommand{\qwGenMean}{59.9}
\newcommand{\qwPS}{71.2}

\begin{document}
\bstctlcite{IEEEexample:BSTcontrol}

\title{``Subtask Is All You Need'' (and some more): A Subtask-Conditioned Control DiT for Robot Manipulation on VLABench}

\author{\IEEEauthorblockN{Amrit Lal Singh}
\IEEEauthorblockA{\textit{ragento.ai}\\
\href{mailto:amrit@ragento.ai}{amrit@ragento.ai}}
\and
\IEEEauthorblockN{Smarak Kanjilal}
\IEEEauthorblockA{\textit{ragento.ai}\\
\href{mailto:smarak@ragento.ai}{smarak@ragento.ai}}
}

\maketitle
\pagestyle{plain}\thispagestyle{plain}

\noindent{\bfseries\fontsize{9}{10.8}\selectfont\textit{Abstract.}~Traditional vision-language-action (VLA) models often pair a vision-language model (VLM) with a diffusion-based action head and train the two end-to-end, while agentic approaches use a frontier LLM to control the arm in a closed loop, which is expensive and time-consuming. We need a planner because often tasks are extremely complicated and require recognition of characters or changed environments, which is extremely hard to distil into a small network without memorisation. We separate the two: a VLM understands the environment, plans the task as a sequence of subtasks, and points to the objects of interest once per episode. Our perception system, built from existing models, turns these points into 3-D positions, and then a small controller network, the Control DiT, executes the subtasks one by one. The Control DiT is the only part we train. Finally, two training-free recovery rules, one for the perception system and one for the execution system, let the robot recover when an object has no position or a grasp fails. On the VLABench test episodes, our system sets a new state of the art with a \resPct{}\% success rate, \resMargin{} points above the previous best published result, and even with a small open-weights planner it comes within 0.1 point of that previous best. The planner never stalls the control loop, which gives us a way to use the logical abilities of the frontier models, both closed and open-weights, while keeping the control loop lightweight.\par}
\vspace{4pt}
\noindent{\bfseries\fontsize{9}{10.8}\selectfont\textit{Index Terms.}~vision-language-action models, hierarchical control, large language models, flow matching, VLABench, manipulation\par}

\section{Introduction}
Asked to take the cybersecurity book, a robot has to read the spines, see that the book stands in a shelf, decide that it must be pulled clear before anything else, and then close a gripper on a thin spine and draw it out, ten commands a second. Large vision-language models are now good at the first half of that job. They are poorly suited to the second half, which is repetitive, bound by latency and tied to the arm and the environment. Most VLA models still ask one combined network to do both~\cite{black2024pi0,kim2024openvla,pi2025pi05,brohan2023rt2,shao2025large}: the recent VLABench entries report models of 1.7 to 10.5\,B parameters trained to emit actions~\cite{xiaomi2026xr1,unitas2026,rynnlatent2026}. Other systems give a large model both jobs: it writes the code that perceives and controls the robot~\cite{liang2023cap,huang2023voxposer}, and in later agentic systems it also runs and repairs those programs, some while the task runs and some beforehand~\cite{aspire2026,fu2026cap,naouali2026vlcp}. Keeping a frontier model at work like this takes a great deal of time and money.

\begin{figure*}[t]
\centering
\includegraphics[width=0.98\textwidth]{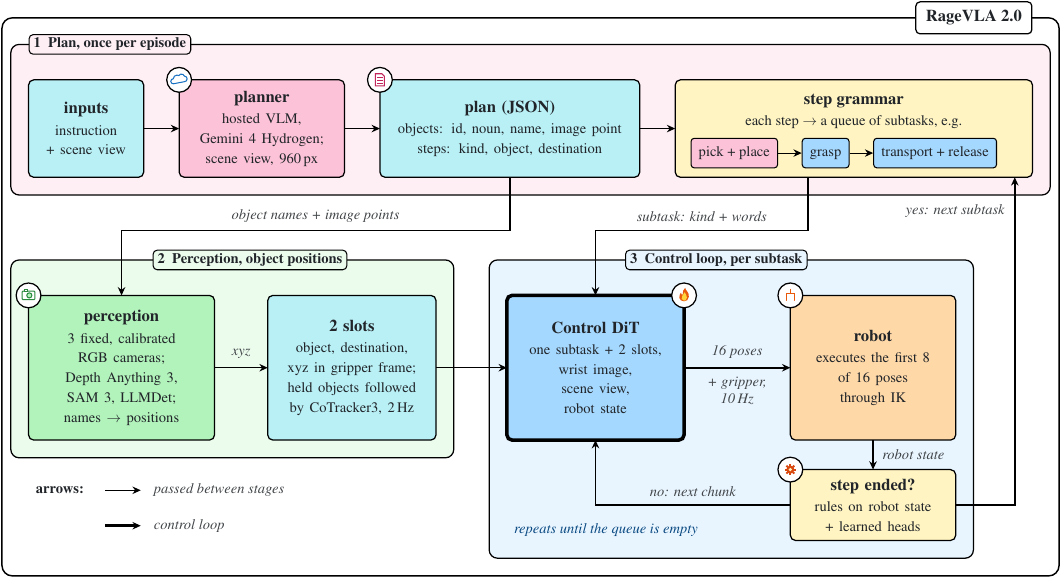}
\caption{\ragevla{}. A hosted vision-language model writes the plan once per episode. A step grammar expands each step into subtasks. Perception, built from existing models, binds the names to start positions, and CoTracker3 follows held objects. \cdit{} receives one subtask at a time with its two positions, and in most cases a rule on the robot's state decides when the subtask has ended. A failed grasp is retried (Sec.~\ref{sec:recovery}).}
\label{fig:loop}
\end{figure*}

Asking one network for both has a cost, because fine-tuning a vision-language model on robot actions can erode the knowledge it was chosen for~\cite{driess2025knowledge,hancock2025actions,zhou2025chatvla,zhang2026uam,fang2025intention}, and the resulting policies may follow what they see instead of what the instruction says~\cite{fang2026vision}. We therefore separate the two kinds of work. A large vision-language model plans once per episode, and a small trained controller carries out the motion. The interface between them is a \emph{subtask}: a step kind from a fixed list, the object it acts on and, when there is one, its destination. The planner names each object and points to it in the image, but never writes a 3-D coordinate. Perception, built entirely from existing models, attaches a 3-D position to each name. Control DiT then executes one subtask at a time, and in most cases a rule on the robot's state decides when the subtask has ended (Fig.~\ref{fig:loop}). We call the system RageVLA\,2.0.

Hierarchical control is well known (Sec.~\ref{sec:related}), and our earlier RageVLA~\cite{singh2026rage} already separated perception from execution. What we add is a combination that keeps the learning small: the interface is a typed subtask, the only trained component never receives the original instruction, and we show on a full benchmark that this holds up on the tracks that demand knowledge. Because the large model is called once, its latency and cost stay the same however long the motion is, and planning costs about \$0.015 per episode. The controller predicts gripper poses in end-effector space, which may make it easier to use other robots' data and to move to another arm by changing the inverse-kinematics solver. It has about 0.3\,B trained parameters on its test-time path and was trained on a single GPU. The depth, segmentation and tracking models and the controller's two encoders add about 4.1\,B frozen parameters and, like the hosted planner, are used as released (Fig.~\ref{fig:frozen}).

On the full VLABench test~\cite{zhang2024vlabench} the system succeeds in \resTotal{} of 2{,}460 episodes (\resPct{}\%), a new state of the art on the benchmark and a \resRel{}\% relative improvement over the previous best published result (Table~\ref{tab:published}). It does so with about 0.3\,B trained parameters, where the systems that state a size report 1.7 to 10.5\,B in total. Averaged over the four tracks that test generalisation, success is \resGenMean{}\%, against \resGenBest{}\% for the next best system. Moving from in-distribution to cross-category scenes costs us 4.8 points, and costs the other systems 19.8 to 55.0 points, not counting the model-card baselines, which come from a different evaluation (Fig.~\ref{fig:headline}). With an open-weights planner, Qwen4-35B-A3B, the same system succeeds in \qwTotal{} episodes (\qwPct{}\%), within 0.1 point of the previous best published result.

Our contributions are:

\begin{itemize}
\item a typed, coordinate-free subtask interface between a large planner and a small controller, with a step grammar in which most step ends can be read from the robot's state (Sec.~\ref{sec:method});
\item Control DiT, a controller with about 0.3\,B parameters on its test-time path, which is the only trained part of the system (Secs.~\ref{sec:perception} to~\ref{sec:frozen});
\item two training-free recovery rules for the closed loop: one supplies a position when perception finds none, the other retries a failed grasp faster. Together they raise the success rate by 4.6 points with the hosted planner and 3.4 with an open-weights one (Secs.~\ref{sec:recovery} and~\ref{sec:effect});
\item an evaluation on all 2{,}460 VLABench test episodes, comparing generalisation against published results and reporting cost, plans and failures (Sec.~\ref{sec:exp}).
\end{itemize}

\section{Related Work}
\label{sec:related}
\parhead{Vision-language-action policies} $\pi_0$ and $\pi_{0.5}$ pair a vision-language model with a flow-matching action expert~\cite{black2024pi0,pi2025pi05}, and CogACT and GR00T N1 also give the action its own diffusion or flow-matching module~\cite{li2024cogact,nvidia2025grt}. OpenVLA and its fine-tuned variant decode actions from a 7\,B model~\cite{kim2024openvla,kim2025oft}, and RT-2 co-fine-tunes a vision-language model on robot and web data~\cite{brohan2023rt2}. Gemini Robotics builds a generalist policy on a frontier model~\cite{geminirobotics2025gemini}, SmolVLA goes the other way and makes the model small~\cite{shukor2025smolvla}, and world-action models such as DreamZero predict future video together with the actions~\cite{ye2026world}. RDT is a diffusion foundation model for bimanual manipulation~\cite{liu2025rdt}, and Octo is a generalist policy with a diffusion action head~\cite{octo2024}. In all of them the model that knows about the world also produces the motion, so improving the knowledge means retraining the policy. Several works try to protect that knowledge during action training, by stopping or weakening the gradient from the action expert~\cite{driess2025knowledge,chen2025internvla}, by writing actions as language~\cite{hancock2025actions}, or by training in phases~\cite{zhou2025chatvla}. We avoid the problem by not training the knowledgeable model at all.

\parhead{Language models as planners and programmers} Large language models can break a task into steps without further training~\cite{huang2022language}, and a few examples or a program-like prompt make the steps easier to execute~\cite{song2022llm,singh2022progprompt}, which is also how we use our plan library. SayCan grounds a language model's plan in a library of learned skills~\cite{ahn2022saycan}, and Inner Monologue feeds the outcome of each step back to the planner~\cite{huang2022inner}. Code as Policies has the model write policy code that calls perception and control primitives~\cite{liang2023cap}, VoxPoser composes 3-D value maps with code written by a language model~\cite{huang2023voxposer}, CaP-X studies such coding agents systematically~\cite{fu2026cap}, and VLCP rewrites the control code while the episode runs~\cite{naouali2026vlcp}. ASPIRE gives a coding agent the whole task: it writes, runs and repairs programs on perception and planning tools and keeps the working repairs as reusable skills~\cite{aspire2026}. K9D-v2 is close to us in calling the model early and only once: it plans once per task from the first image and then runs general skills, with no learned motor policy, on LIBERO-PRO~\cite{jaisingh2026one}. We also call the planner only once, before the first motion, but a trained controller carries out its plan.

\parhead{Hierarchies and their interfaces} Between the instruction and the motion, earlier systems place language steps~\cite{shi2025hirobot,belkhale2024rt,zawalski2024robotic,smith2024steer}, object locations, keypoints or marks~\cite{stone2023moo,huang2024rekep,liu2024moka,liu2024okrobot,sundaresan2023kite,yuan2024robopoint}, or paths and masks drawn on the image~\cite{li2025hamster,gu2023rt,zhang2025peek}. PIVOT draws candidate actions on the image and lets the vision-language model choose among them~\cite{nasiriany2024pivot}. Steerable Policies accept several of these at once~\cite{chen2026steerable}. Three systems are close to ours. HiVLA sends a subtask instruction and a bounding box to a flow-matching diffusion transformer~\cite{yang2026hivla}, DexGraspVLA has the planner mark the target with a box, which is turned into a mask for a diffusion controller that grasps it~\cite{zhong2025dexgraspvla}, and GSL passes skill-object pairs to a low-level policy that acts in the object's frame~\cite{zhao2025generalizabl}. Our interface is a typed step from a fixed list with up to two 3-D positions, and it uses no box or mask. Recent studies compare such design choices in controlled experiments~\cite{hu2026matters,gao2025vla}, and Fast Plans, Faithful Actions studies the gap between a planner's output and what the low-level policy then does~\cite{xie2026fastplans}. Knowing when a step has ended is part of the same problem: Plan-Seq-Learn has the language model name a termination condition for each stage~\cite{dalal2024plan}, and SeqVLA learns a completion head~\cite{yang2025single}.

\parhead{Action generation from given positions} Control DiT uses flow matching~\cite{lipman2023flow} with a diffusion transformer~\cite{peebles2023dit} and predicts actions in chunks, as ACT does~\cite{zhao2023learning}. Diffusion Policy brought diffusion to robot actions~\cite{chi2023diffusion}, and later work moved it to transformers~\cite{dasari2024ingredients} and to 3-D scene inputs~\cite{ke2024d}. Its image and text encoders stay frozen, much as R3M and masked visual pre-training freeze their visual encoders~\cite{nair2022rm,radosavovic2022real}. Policies that act on object-centric 3-D inputs or keypoints cope better with changes such as new backgrounds, clutter or object instances~\cite{zhu2023learning,haldar2025point,zhang2025atk}, and we follow the same idea by giving the controller the positions of the target and the destination.

\parhead{Failure detection and recovery} One line of work detects failures of a learned policy at run time~\cite{agia2024unpacking,xu2025detect,gu2025safe}. Another uses a language or vision-language model to detect, explain or anticipate a failure so that it can be corrected~\cite{liu2023reflect,guo2024doremi,ma2026cyclevla}, or trains on generated failure data, in some cases with recovery actions~\cite{duan2024aha,dai2024racer,lin2026failsafe}. Closest to our recovery rules are methods that leave the policy unchanged. Backtrack retraces the arm's recent motion when a small learned head predicts failure~\cite{landeg2026you}, CoRe realigns the robot with an imagined continuation~\cite{zhang2026imagining}, and the winning entry of the 2025 BEHAVIOR Challenge corrects failed grasps with a rule on the gripper~\cite{larchenko2025task}. Our grasp rule needs no learned predictor, and it also speeds up the retries. Running policies faster than their demonstrations has been studied on its own~\cite{arachchige2025sail,guo2025demospeedup}.

\parhead{Benchmarks and the models we build on} Several benchmarks change the objects, instructions or surroundings after training to see what a policy has really learned~\cite{fang2025intention,pumacay2024colosseum,zhou2025libero,fei2025libero}. VLABench does this for language-conditioned manipulation in several tracks, among them in-distribution, cross-category, common sense, semantic instruction and unseen texture~\cite{zhang2024vlabench}. Recent entries include Xiaomi-Robotics-1~\cite{xiaomi2026xr1}, UNITAS~\cite{unitas2026}, Bridge-WA~\cite{bridgewa2026}, ERVLA~\cite{sun2026ervla}, RynnVLA-Latent~\cite{rynnlatent2026} and, concurrent with our work, a world-action model trained largely on video-only demonstrations~\cite{jiang2026wamssil}. The best published average before ours is 62.5\%, from Gnomon4D, a world-action model released in November 2026~\cite{dang2026gnomon4d}. Like TiPToP, which joins released models to a motion planner and needs no robot data~\cite{shen2026tiptop}, we assemble perception from existing parts: Depth Anything~3~\cite{lin2025da3}, SAM~3~\cite{sam3team2025}, an open-vocabulary detector~\cite{fu2025llmdet} and a point tracker~\cite{karaev2025cotracker3}, a kind of model that has also been used to imitate from a few demonstrations~\cite{vecerik2023robotap}. The controller's images and words are encoded by C-RADIOv4~\cite{ranzinger2026cradiov4} and SigLIP~2~\cite{tschannen2025siglip2}. The training data includes VLABench's own trajectories and data from MimicGen, RoboCasa and LIBERO~\cite{mandlekar2023mimicgen,nasiriany2024robocasa,liu2023libero}.

\section{RageVLA 2.0}
\label{sec:method}

\subsection{Division of work}
\label{sec:decouple}
\begin{figure*}[t]
\centering
\includegraphics[width=0.98\textwidth]{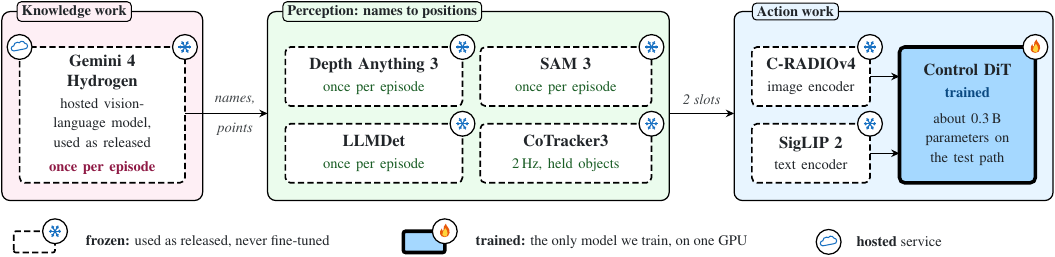}
\caption{Every model in the system. Dashed boxes with a snowflake are used as released and never fine-tuned; the box with a thick outline is the only model we train. Where a rate is shown, it is how often that model runs; the controller's models run at every controller call, apart from SigLIP~2, which runs once per subtask.}
\label{fig:frozen}
\end{figure*}

As Fig.~\ref{fig:frozen} shows, only Control DiT is trained; the hosted planner, the four perception models and the two encoders are used as released. The planner passes on step kinds, short names and image points, and perception resolves the points into positions. The planner passes neither the instruction nor any 3-D coordinate, so each side can be swapped for a better model without touching the other.

\subsection{Subtasks}
\begin{figure*}[t]
\centering
\includegraphics[width=0.98\textwidth]{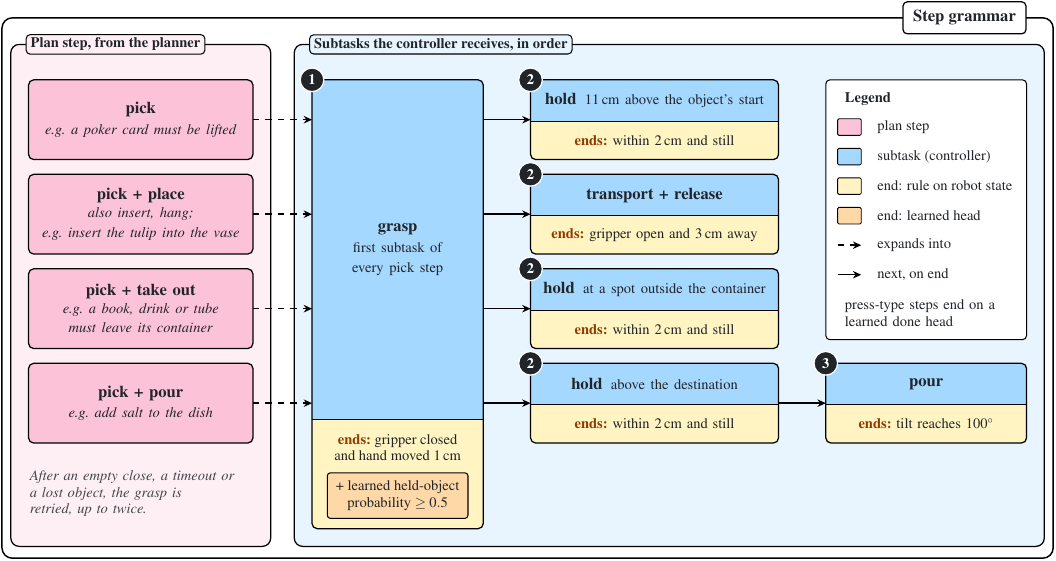}
\caption{The step grammar. Each plan step expands into the subtasks the controller receives (blue). Most subtasks end by a rule on the robot's state (yellow). The grasp end also reads a learned held-object head, and press-type steps a learned done head.}
\label{fig:grammar}
\end{figure*}

VLABench's ``pick'' ends in different states in different tasks. A poker card must be lifted, while a book, drink or tube must leave its container, so one learned ``pick'' would have no consistent end state. We therefore plan in a grammar of subtasks whose ends can be read from the robot. A plan has a list of objects (an id, a noun, a name and an image point) and a list of steps (a kind, an object id and, when needed, a destination id) drawn from eleven kinds. Before execution, each step is expanded into the subtasks the controller was trained on (Fig.~\ref{fig:grammar}). \emph{Pick} alone becomes a grasp and a hold 11\,cm above the object's start position. \emph{Pick and place}, \emph{insert} or \emph{hang} becomes a grasp and a transport with release. \emph{Pick and pour} adds a hold above the destination and a pour, and \emph{pick and take out} becomes a grasp and a hold at a spot outside the container (Table~\ref{tab:examples}).

\begin{table}[!tb]
\centering
\caption{Plan-library lines from training episodes, as they appear in the planner's prompt, and the subtasks they expand into.}
\label{tab:examples}
\footnotesize
\setlength{\tabcolsep}{3pt}
\begin{tabular}{L{2.6cm}L{2.5cm}L{2.5cm}}
\toprule
Instruction & Plan steps & Subtasks \\
\midrule
Please take the book cybersecurity & pick book; take\_out book from shelf & grasp; hold at a spot outside the shelf \\
Put the pluto into the giftbox & pick toy; place toy in gift box & grasp; transport and release \\
Please select the painting of style rococo & press right red button & press (learned done head) \\
Add salt to the dish & pick salt shaker; pour into dish & grasp; hold above; pour \\
Insert the tulip into the vase & pick tulip; insert tulip in vase & grasp; transport and release \\
\bottomrule
\end{tabular}
\end{table}

Most steps end by a rule on the robot's own state. A grasp ends when the gripper has closed and the hand has moved 1\,cm, a hold when the held object is within 2\,cm of its target and still, a release when the gripper is open and 3\,cm away, and a pour when the tilt reaches 100 degrees. Learned heads are used in two places: a grasp also needs a held-object probability of at least 0.5 to end, and press-type steps end on a learned done head. Two further conditions are left out of Fig.~\ref{fig:grammar}. A hold also ends when the object is within 6\,cm of its target and has been still for 8 steps, and a pour also requires the held object to be within 15\,cm of the receiver. When a step ends, the next subtask is issued, with the held object's position taken from the tracker. Without recovery, one grasp is re-issued after an empty close; with the recovery of Sec.~\ref{sec:recovery}, failed grasps are retried up to twice.

\subsection{The planner}
\label{sec:planner}
The planner is Gemini 4 Hydrogen~\cite{gemini4hydrogen}, a hosted vision-language model, run with high thinking, high media resolution and temperature 0. Once per episode it receives the instruction and the forward-camera image of the start state (rendered at 480\,px and sent at 960\,px), and it returns one JSON object under a fixed schema. The object first lists what is in the scene, including the containers and surfaces that can receive an object and the buttons that can be pressed. Each entry has an id, a noun, a name and a point on the object in the image. Then come the ordered steps, each with a kind, an object id and a destination id or null. Any model that returns this JSON can serve as the planner, hosted or self-hosted, with no change to the rest of the system. If the primary model blocks a request or is rate limited, a second hosted model (Gemini 3.8 Flash) answers; this happened for 48 of the 2{,}460 episodes.

The planner has to name things the way the rest of the system needs, so we designed the prompt along with the interface. It has five parts (Table~\ref{tab:prompt}): subtask simplification rules, overall rules, format rules, a library and the output format.

\begin{table}[!tb]
\centering
\caption{Structure of the planner prompt.}
\label{tab:prompt}
\footnotesize
\setlength{\tabcolsep}{3pt}
\begin{tabular}{L{1.9cm}L{5.4cm}}
\toprule
Part & Contents \\
\midrule
Subtask simplification rules & one action per step; only the steps the task needs, with no move, release or look steps; the fewest steps and short plain names; a picked item is finished with a take-out or with a place on the scene's receiving object; several objects mean repeated pick and place \\
Overall rules & decide which object the instruction means (shape first, then colour, then printed text) and resolve indirect references; for reasoning tasks decide first which objects must move; paintings are never picked and their buttons are pressed; anything standing in a shelf, fridge or rack is picked and taken out; do not open what is open \\
Format rules & every object a step uses is in the object list with its point on the object's centre; place, insert, hang and pour always have a destination that is a real receiving object from the list; take-out names its container; object names are short and never repeated \\
Library & eight worked examples and 18 instruction-to-plan lines from training episodes, with general knowledge for telling look-alikes apart (mahjong suits, card ranks) \\
Output format & one JSON object: the objects (id, noun, name, a point in the image) and the steps (kind from a fixed list of eleven, object, destination or null) \\
\bottomrule
\end{tabular}
\end{table}

Four rules have the most effect on the later stages. A shelf, fridge, rack or box that an object stands in is listed as an object and becomes the destination of the take-out step. A painting is never picked. It is selected by pressing its button, and the plan names the button by position (left, middle or right) because the controller reads the step's name word for word. When an instruction asks for an item and the scene has a receiving object for it, such as a plate, gift box, mat or tray, the plan places the item there even if the instruction does not say so. The plan also uses the fewest steps the task needs, with short plain names.

The library is copied from training episodes, and the prompt contains no test instruction, answer or scene fact. Fine-tuned systems learn from the training demonstrations through gradient updates. We instead give the planner, at inference, instructions that simplify the task and a library of correct plans on the training tasks.

\subsection{Perception: object slots from existing models}
\label{sec:perception}
Four released models and a fixed binding rule produce every position the controller receives. The input is the start state seen by VLABench's three fixed, calibrated cameras. Depth Anything~3~\cite{lin2025da3}, given the known camera poses and a cross-view chain, produces a scene cloud. Objects are segmented in two ways. SAM~3~\cite{sam3team2025} is prompted with the planner's nouns and given the planner's point. An open-vocabulary detector (LLMDet~\cite{fu2025llmdet}) is prompted with generic words such as ``object'' and ``item'' instead, and its boxes are passed to SAM~3. We then bind each planned object to the segmented object whose projected footprint has the highest intersection over union with the mask at the planner's point, and lift the masks to the robot base frame. These object slots are built from the plan before the episode starts. During the episode CoTracker3~\cite{karaev2025cotracker3} follows held objects at 2\,Hz and updates their slots.

Binding depends on the planner's point. If it lands on a holder, a rack or a neighbouring object, the wrong mask is bound, so the prompt asks for a point on the centre of the object itself.

\subsection{Control DiT}
\label{sec:controller}
\begin{figure*}[t]
\centering
\includegraphics[width=0.98\textwidth]{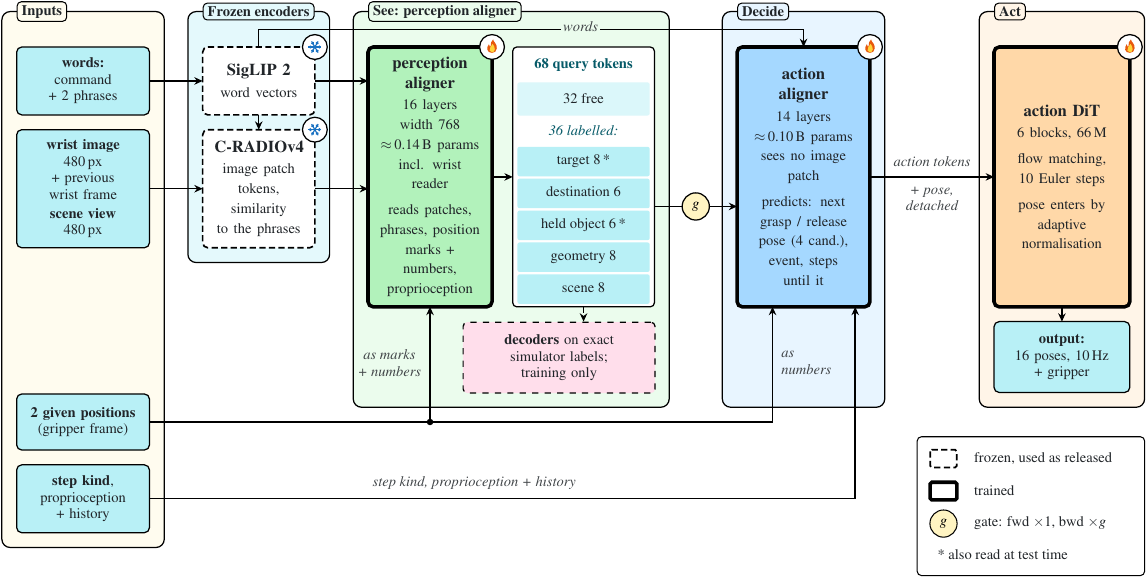}
\caption{Control DiT. Frozen encoders (dashed) feed a perception aligner that emits 68 query tokens; small decoders on exact simulator labels train it and are dropped at test time, except two small heads (starred) that are also read at test time: the target centre, passed detached to the action aligner, and the held-object probability used by the grasp rule. The gradient gate $g$ limits how much of the action loss reaches the perception aligner. The action aligner sees no image patch. The action DiT cross-attends to the action aligner's tokens and is conditioned on a detached next-pose prediction.}
\label{fig:arch}
\end{figure*}

The controller never receives the original instruction. At each step it gets a wrist image and a view of the whole scene, both at 480\,px, along with the step kind, a short command and two phrases naming the object and the destination. It also gets the two positions in the gripper's frame and the robot state with a short history. Two frozen encoders turn the images and words into features: C-RADIOv4~\cite{ranzinger2026cradiov4} for image patches and SigLIP~2~\cite{tschannen2025siglip2} for words. For each patch of the current wrist image and the scene view we also compute the cosine similarity to the object and destination phrases, using C-RADIOv4's SigLIP~2 adaptor, which shows the controller where the named objects appear. Three trained parts follow (Fig.~\ref{fig:arch}).

\begin{enumerate}
\item The perception aligner (16 layers, width 768, about 0.14\,B parameters with its wrist reader) reads the wrist patches, the scene view, the previous wrist frame, the phrases and proprioception. The two given positions are painted onto the patches as marks and also given as numbers. Its output is only 68 query tokens: 36 in labelled groups (target 8, destination 6, held object 6, geometry 8, scene 8) and 32 free tokens. Small decoders read each labelled group and are trained on exact simulator labels; SG-VLA also co-trains auxiliary decoders of this kind~\cite{tu2026sg}.
\item The action aligner (14 layers, about 0.10\,B) never sees an image patch. From the 68 tokens, the given positions, proprioception, the step kind and the words, it predicts the next grasp or release pose (four candidates), the event type and the number of steps until that event.
\item The action DiT (6 blocks, 66\,M parameters with its modulation layers) is a flow-matching transformer. It cross-attends to the action aligner's tokens and is conditioned on the predicted pose through adaptive normalisation. In 10 Euler steps it produces a gripper command and a chunk of 16 gripper poses at 10\,Hz (position and a 6-D rotation, relative to the current gripper frame); the first 8 poses are executed through inverse kinematics.
\end{enumerate}

\parhead{Actions are gripper poses} We chose end-effector poses over joint angles for data and robot coverage. End-effector actions have been used to deploy one policy on several arms~\cite{chi2024universal} and to train on pooled data from many robots~\cite{embodimentcoll2023open}, and a recent scaling study finds that a shared action format relative to the end effector is critical for transfer between robots~\cite{wang2026rethinking}. A second study finds that the two spaces complement each other, with joint space better for control stability and task space better for generalisation~\cite{feng2026demystifying}. In our system the inverse-kinematics solver handles the joint angles, which differ from robot to robot, so one controller may be able to use the demonstrations of other robots and sources, and to run on another arm by swapping the solver. In our evaluation the poses go through the solver that VLABench's own evaluator uses, an iterative, regularised Jacobian-based solver in MuJoCo's dm\_control, which we do not modify.

The action parts see only the 68 tokens and a detached target estimate, with no image patches, so the action has to use the given positions. We also limit how much the action loss can change the perception aligner. A gradient gate $g$ scales its gradient there: 0 at first, 0.1 in the main phase and 0 in the cooldown. Knowledge Insulation stops the gradient from its action expert into the vision-language backbone~\cite{driess2025knowledge}, and InternVLA-M1 weakens it~\cite{chen2025internvla}, in both cases to protect a pre-trained model. At test time the sampler starts from zero noise, so the output is a deterministic function of the inputs. This gives up the sampler's ability to produce alternative motions, which these tasks do not need because the given positions fix the intended motion. The step-kind embedding has 32 entries to cover the verbs of all training sources; after expansion, the eleven plan kinds use a subset of them.

\subsection{Recovery: two training-free additions}
\label{sec:recovery}
We add two recovery rules to the closed loop. Neither needs training, and each is the same for every object and task.

\parhead{Grounding recovery} Thin, narrow or flat objects, such as cards, tubes and mats, can fail every quality filter that lifts a mask to a 3-D position, and without a position the arm does not move. For a planned object in this state, we take the predicted depth inside the SAM~3 mask without the filters. If the mask is empty or covers more than 5\% of the image, we use a 4-pixel disc at the planner's point instead. We remove robot pixels, keep the points within 3\,cm of the 25th percentile of depth, and take the median of their 3-D points as the position. Objects that already have a position are untouched, and no simulator state is used.

\parhead{Grasp recovery} We detect a failed grasp from the gripper state alone, in three cases. An empty close is when the gripper is commanded closed and closes fully for 3 control steps. A lost object gives the same signal during a carry, place or pour. A timeout is when 100 control steps pass with the hand shut and no successful grasp. After an empty close or a timeout the arm opens, backs off 20\,cm along the tool axis, observes again and restarts the grasp step. After a lost object it opens, backs off 10\,cm and runs the plan again from that object's grasp, using the tracker's last good position. Each is allowed twice. From the first retry to the end of the episode the arm runs at up to eight times the normal step, capped at each joint's speed limit in the robot model that VLABench provides; before the first failure the speed is unchanged. Retreat steps and retries count against the unchanged step budget, and the planner is not called again.

\subsection{What is trained, and what it costs to run}
\label{sec:frozen}
Control DiT has about 0.3\,B trained parameters on the path of every controller call: 0.14\,B in the perception aligner, 0.10\,B in the action aligner and 66\,M in the action DiT. The label decoders are used only in training, apart from two small heads. The frozen models add about 4.1\,B, of which the two encoders are 1.2\,B and the perception models 2.9\,B (Table~\ref{tab:compute}), for about 4.4\,B in all without the planner. The systems in Table~\ref{tab:published} that state a size report 1.7 to 10.5\,B parameters in total. One controller call covers a chunk of 8 executed poses, or 0.8\,s of motion. The hosted planner, whose size is not published, is called once per episode.

\begin{table}[!tb]
\centering
\caption{Parameters by component. Only the controller is trained.}
\label{tab:compute}
\footnotesize
\setlength{\tabcolsep}{2.5pt}
\begin{tabular}{L{2.8cm}L{1.4cm}L{0.9cm}L{2.5cm}}
\toprule
Component & Parameters & Trained & Runs \\
\midrule
Planner (Gemini 4 Hydrogen, hosted) & n/s & no & once per episode \\
Depth Anything 3 & 1.7\,B & no & once per episode \\
SAM 3 & 0.86\,B & no & once per episode \\
LLMDet & 0.34\,B & no & once per episode \\
CoTracker3 & 25\,M & no & 2\,Hz \\
SigLIP 2 text tower & 0.71\,B & no & once per subtask \\
C-RADIOv4 & 0.50\,B & no & every controller call \\
Perception aligner, action aligner, action DiT & 0.14\,B, 0.10\,B, 66\,M & yes & every controller call \\
Label decoders & -- & yes & training only, apart from two small heads \\
\bottomrule
\end{tabular}
\end{table}

\section{Training the Controller}
\label{sec:train}
Control DiT is trained on VLABench's released demonstrations and extensions; about 8{,}000 episodes of generated failure, recovery and disturbance data on VLABench scenes; our procedural generator on a Franka Panda arm; and RoboCasa365~\cite{nasiriany2026robocasa}, MimicGen, ManiSkill~\cite{tao2024maniskill}, LIBERO and robomimic~\cite{mandlekar2021matters} data. VLABench's test episodes are never in the index. We cut each demonstration into the subtasks of Fig.~\ref{fig:grammar}: grasp, the three kinds of hold, transport with release, pour and the press-type steps. Each cut carries a words-only command and two phrases, an object slot (the centre of the object's upright box at the start of the step), a destination slot (the receiver's centre), a done label that is set once the subtask's result holds and stays true, and labels for the perception objectives (Table~\ref{tab:objectives} in the appendix).

The positions and labels come from the simulators, so the perception models of Sec.~\ref{sec:method} are not run during training; they supply the positions only at test time. To prepare the controller for their errors, the positions given in training carry log-normal error (median 1.2\,cm, 90th percentile 5.6\,cm, capped at 8\,cm) and are hidden on 15\% of rows. Keypoint-conditioned policies have been trained with noisy inputs for the same reason~\cite{cao2025corresponden,tziafas2025parse}. A quarantine list drops 1{,}146 episodes that never succeed under replay. A further 1{,}921 episodes were regenerated for flower and eight other tasks with the benchmark's own expert and a ten-of-ten hold check.

We trained on a single NVIDIA L40 (48\,GB) with batch size 128, AdamW, an exponential moving average of the weights and linear learning-rate decay, at about 27 rows per second. The cited checkpoint is the average at 6.4\,M rows, about 65 hours on that GPU at this rate. Appendix~\ref{app:impl} lists the settings.

\section{Experiments}
\label{sec:exp}

\subsection{Protocol}
We evaluate the whole system on all 2{,}460 episodes of the VLABench test suite, with one rollout per episode, VLABench's own step budget, no oracle parts, live tracking and 16 parallel simulator workers. The suite has five tracks: in-distribution (T1, 500 episodes), cross-category (T2, 460), common sense (T3, 500), semantic instruction (T4, 500) and unseen texture (T6, 500). The track numbered 5 is not released. The ten tasks are add condiment, insert flower, and select book, chemistry tube, drink, fruit, mahjong, painting, poker and toy; the unique-type and $n$-th largest variants of mahjong and poker in T3 count with their task. Success is the benchmark's own task check, and every success is within the step budget. An episode that ends in a simulator error counts as a failure. The controller runs with EMA weights and zero start noise. The 2{,}460 plans are produced once and cached before the evaluation, and recovery (Sec.~\ref{sec:recovery}) is on in every result reported with it.

\subsection{Main result}
\begin{figure}[t]
\centering
\includegraphics[width=0.98\columnwidth]{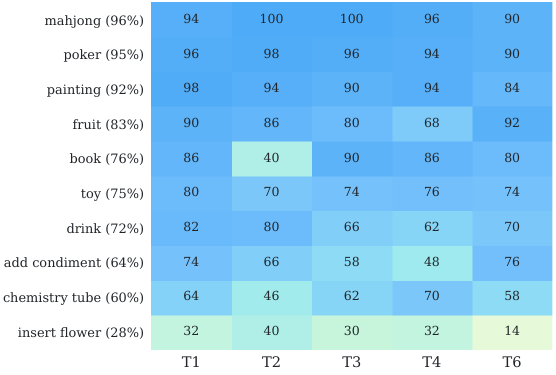}
\caption{Success (\%) per task and track, with the task total in parentheses.}
\label{fig:heatmap}
\end{figure}

RageVLA\,2.0 succeeds in \resTotal{} of 2{,}460 episodes (\resPct{}\%), with a progress score of \resPS{} (Table~\ref{tab:main}). Success is \resTone{}\% on T1 and stays between \resTfour{}\% and \resTtwo{}\% on the four tracks that test generalisation. The strongest tasks are mahjong (240/250), poker (237/250) and painting (230/250), and the weakest are insert flower (58/210) and chemistry tube (150/250) (Fig.~\ref{fig:heatmap}, Table~\ref{tab:pertask}).

\begin{table}[t]
\centering
\caption{Full VLABench test with recovery, one rollout per episode. The progress score is the benchmark's own.}
\label{tab:main}
\footnotesize
\setlength{\tabcolsep}{3pt}
\begin{tabular}{lrrrr}
\toprule
Track & Episodes & Successes & Success (\%) & Progress (\%) \\
\midrule
T1 in-distribution & 500 & 398 & 79.6 & 88.1 \\
T2 cross-category & 460 & 344 & 74.8 & 83.8 \\
T3 common sense & 500 & 373 & 74.6 & 82.0 \\
T4 semantic instruction & 500 & 363 & 72.6 & 80.7 \\
T6 unseen texture & 500 & 364 & 72.8 & 83.0 \\
\midrule
\textbf{All} & 2{,}460 & \textbf{1{,}842} & \textbf{74.9} & \textbf{83.5} \\
\bottomrule
\end{tabular}
\end{table}

\subsection{Effect of recovery}
\label{sec:effect}
Table~\ref{tab:recovery} gives each planner's result with and without recovery, using the same prompt, controller and step budget. With Gemini 4 Hydrogen, recovery raises success from \resNoRecPct{}\% to \resPct{}\% (112 more episodes, 4.6 points). With Qwen4-35B-A3B it raises success from \qwWithoutPct{}\% to \qwPct{}\% (83 more episodes, 3.4 points). Every track improves in both settings. The largest per-task gains with Qwen4 are on paintings (138 to 159 of 250), chemistry tubes (107 to 127) and fruit (156 to 173); mahjong is the one task that loses (165 to 157 of 200). We ran the two additions together and did not measure either alone on the full suite.

\begin{table}[t]
\centering
\caption{Effect of recovery on the full test suite, same prompt, controller and step budget. Successes per track; progress score is the benchmark's own.}
\label{tab:recovery}
\footnotesize
\setlength{\tabcolsep}{3pt}
\begin{tabular}{lrrrr}
\toprule
 & \multicolumn{2}{c}{Gemini 4 Hydrogen} & \multicolumn{2}{c}{Qwen4-35B-A3B} \\
\cmidrule(lr){2-3}\cmidrule(lr){4-5}
Track (episodes) & without & with & without & with \\
\midrule
T1 (500) & 392 & 398 & 345 & 360 \\
T2 (460) & 318 & 344 & 265 & 275 \\
T3 (500) & 339 & 373 & 268 & 294 \\
T4 (500) & 346 & 363 & 277 & 286 \\
T6 (500) & 335 & 364 & 296 & 319 \\
\midrule
\textbf{All} (2{,}460) & 1{,}730 & 1{,}842 & 1{,}451 & 1{,}534 \\
Success (\%) & 70.3 & 74.9 & 59.0 & 62.4 \\
Progress score & -- & 83.5 & -- & 71.2 \\
\bottomrule
\end{tabular}
\end{table}

\subsection{Comparison with published results}
\label{sec:compare}
\begin{figure*}[t]
\centering
\includegraphics[width=0.96\textwidth]{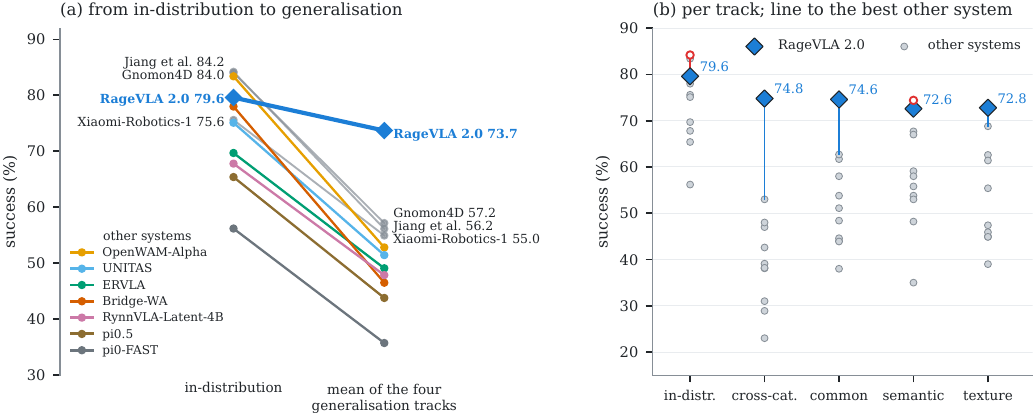}
\caption{VLABench results as printed in each source. (a) Each system's in-distribution success and its mean over the four generalisation tracks. (b) Success per track: grey dots are the other systems, diamonds are RageVLA\,2.0, and the line runs to the best other system.}
\label{fig:headline}
\end{figure*}

Table~\ref{tab:published} and Fig.~\ref{fig:headline} compare our result with the VLABench results we could read in each paper, copied as printed, along with the model sizes they report. Over all five tracks RageVLA\,2.0 averages \resPct{}\%, against 62.5 for Gnomon4D~\cite{dang2026gnomon4d} and 61.8 for the semi-supervised world-action model of Jiang et al.~\cite{jiang2026wamssil}. That is a margin of \resMargin{} points, or \resRel{}\% relative to the previous best. RageVLA\,2.0 is highest on cross-category (\resTtwo{}\%), common sense (\resTthree{}\%) and unseen texture (\resTsix{}\%). On semantic instruction it reaches \resTfour{}\%, behind the 74.4\% of Jiang et al., and on in-distribution scenes three systems are ahead of our \resTone{}\%: Jiang et al. (84.2\%), Gnomon4D (84.0\%) and OpenWAM-Alpha (83.4\%). The average over the four generalisation tracks, which we compute from the printed values, is \resGenMean{}\% for us, \resGenBest{}\% for Gnomon4D and 55.0\% for Xiaomi-Robotics-1~\cite{xiaomi2026xr1}. From in-distribution to cross-category scenes our success drops by 4.8 points, while the other systems drop by between 19.8 (RynnVLA-Latent) and 55.0 points (Bridge-WA), leaving out the two model-card rows.

\begin{table}[t]
\centering
\caption{Success rate (\%) on the VLABench evaluation tracks, as printed in each source.}
\label{tab:published}
\footnotesize
\setlength{\tabcolsep}{2.5pt}
\begin{tabular}{lrrrrrrr}
\toprule
System & ID & CC & CS & SI & UT & Avg. & Size \\
\midrule
\textbf{RageVLA\,2.0 (ours)} & 79.6 & \textbf{74.8} & \textbf{74.6} & 72.6 & \textbf{72.8} & \textbf{74.9} & 0.3 trained \\
RageVLA 2.0, Qwen4 & 72.0 & 59.8 & 58.8 & 57.2 & 63.8 & 62.4 & 0.3 trained \\
\midrule
Gnomon4D & 84.0 & 39.1 & 61.7 & 59.1 & 68.8 & 62.5 & 6.76 \\
Jiang et al. (mixed) & \textbf{84.2} & 42.6 & 62.7 & \textbf{74.4} & 44.9 & 61.8 & n/s \\
Xiaomi-Robotics-1 & 75.6 & 53.0 & 48.4 & 55.8 & 62.6 & 59.1 & 2.6--10.5 \\
OpenWAM-Alpha* & 83.4 & 38.1 & 58.0 & 53.8 & 61.4 & 58.9 & n/s \\
UNITAS & 75.1 & 28.9 & 53.8 & 67.7 & 55.4 & 56.2 & 1.7 \\
ERVLA & 69.7 & 47.0 & 44.0 & 58.0 & 47.4 & 53.2 & n/s \\
Bridge-WA & 78.0 & 23.0 & 51.1 & 67.0 & 45.0 & 52.8 & n/s \\
RynnVLA-Latent-4B & 67.8 & 48.0 & 44.6 & 53.0 & 45.9 & 51.9 & 5.04 \\
$\pi_{0.5}$* & 65.4 & 38.2 & 43.9 & 48.2 & 44.9 & 48.1 & n/s \\
$\pi_0$-FAST* & 56.2 & 31.0 & 38.0 & 35.0 & 39.0 & 39.8 & n/s \\
$\pi_0$ (model card) & 47.0 & 21.2 & 29.1 & 17.3 & 32.2 & 29.4 & n/s \\
$\pi_{0.5}$ (model card) & 40.6 & 22.6 & 18.0 & 16.1 & 25.6 & 24.6 & n/s \\
\bottomrule
\end{tabular}
\par\vspace{3pt}\begin{minipage}{0.97\columnwidth}\scriptsize ID in-distribution, CC cross-category, CS common sense, SI semantic instruction, UT unseen texture. Best value per column in bold. *Quoted from another paper's table. Size: parameters in billions as reported, possibly totals (n/s: not stated in the source we read); ours is the trained count on the test-time path (about 4.4 B with the frozen encoder and perception models of Table~\ref{tab:compute}, without the planner); our first row uses Gemini 4 Hydrogen as the planner and the second Qwen4-35B-A3B, both with recovery. Jiang et al. is the better of two training runs of their mixed model~\cite{jiang2026wamssil}. Model-card rows are VLABench's own fine-tuned baselines on a different evaluation.\end{minipage}
\end{table}

The other systems are trained or fine-tuned end to end on VLABench's demonstrations: VLABench's own $\pi_0$ and $\pi_{0.5}$ baselines are fine-tuned on its tasks, and Xiaomi-Robotics-1 reports training on the in-distribution demonstrations. Our planner adapts through a prompt instead, and the prompt's conventions may help on common sense. Episode counts, step budgets and test-time inputs also differ between the sources or are not stated; ours include calibrated cameras and cached plans. For $\pi_{0.5}$ the table uses the 48.1\% that Xiaomi-Robotics-1 reports. The model cards of VLABench's own $\pi_0$ and $\pi_{0.5}$ baselines list 29.4\% and 24.6\% on a different evaluation. All compared results are arXiv preprints, like ours.

\subsection{Cost}
\label{sec:cost}
Planning all 2{,}460 episodes cost \$35.79 at list prices (about \$0.015 per episode). The planner is called once, before the first motion, so the 10\,Hz control loop never waits for it, and recovery does not call it again. This matters because even a modest inference delay can cost success when objects move~\cite{wen2026vlalagbench}. A self-hosted planner (Sec.~\ref{sec:swap}) likewise answers one request per episode.

\subsection{The plans}
Table~\ref{tab:planprops} checks the 2{,}460 plans on the planner's output alone, and all of them are valid under the schema. Every book and chemistry-tube plan takes the object out of a named container, and 242 of 250 drink plans take the drink out of its container. Every toy and fruit plan ends with a place step. Of the 250 painting plans, 248 name the button by its position and only one names a painting. The mean name of a picked object is 3.3 words.

\begin{table}[t]
\centering
\caption{Properties of the 2,460 plans written for the test suite, measured on the planner's output before the controller runs.}
\label{tab:planprops}
\footnotesize
\setlength{\tabcolsep}{4pt}
\begin{tabular}{L{5.3cm}r}
\toprule
Property & Plans \\
\midrule
Books: take\_out names a container & 250/250 \\
Chemistry tubes: take\_out names a container & 250/250 \\
Drinks: plan takes the drink out & 242/250 \\
Toys: plan has a place step & 250/250 \\
Fruit: plan has a place step & 250/250 \\
Paintings: button named by position (left, middle, right) & 248/250 \\
Paintings: button name mentions a painting & 1/250 \\
\bottomrule
\end{tabular}
\end{table}

\subsection{Where the remaining failures are}
\label{sec:analysis}
Success is lowest on insert flower (28\%), chemistry tube (60\%), add condiment (64\%) and select drink (72\%). The two weakest tasks involve thin objects, flower stems and test tubes. For these, a start position a few centimetres off or a grasp that slips is enough to cause a failure, however good the plan is. Most of the remaining plan-level failures come from ambiguous instructions (for example ``invigorate'' or ``cold drink''), where the planner has to guess which object is meant.

\subsection{Swapping the planner}
\label{sec:swap}
To test the interface we replaced the planner and kept the prompt, perception, controller and recovery the same. With an open-weights planner, Qwen4-35B-A3B~\cite{qwen4card2026} (served as a quantised copy with 4-bit weights and 16-bit activations), the system succeeds in \qwTotal{} of 2{,}460 episodes (\qwPct{}\%, progress score \qwPS{}), counting four simulator physics errors as failures. That is within 0.1 point of the previous best published result (62.5\% for Gnomon4D) and above Xiaomi-Robotics-1 (59.1\%). Its mean over the four generalisation tracks (\qwGenMean{}\%) is above that of every other system we compare with (best: \resGenBest{}\%). Gemini 4 Hydrogen solves 308 more episodes. Its lead is largest on paintings (230 successes against 159), the mahjong tasks (240 of 250 against 185) and toys (187 against 139), while Qwen4 is ahead on insert flower (63 against 58) and books (199 against 191). All of Qwen4's plans are also valid under the schema, and the gap appears to come mostly from which object it picks and where it points.

\section{Discussion}
The generalisation tracks in Table~\ref{tab:published} are our main argument for the split. On cross-category objects the other systems lose far more of their in-distribution success than ours does, which is what the design predicts. Recognising an unseen object category, resolving a common-sense reference and parsing an unusual instruction are all the planner's job, and the planner was trained on far more data about the world than any robot dataset holds. The controller gets its images, the robot state, a step kind, short phrases and two positions, so a new category changes only what the planner names and where perception points.

Because robot data is used only to train Control DiT, a better depth model, segmenter or planner can be dropped in without collecting a single new demonstration. The interface also records what each part produced, so plans can be cached, replayed, and checked against rules without running the robot (Table~\ref{tab:planprops}).

Control DiT was trained on several simulators and benchmarks. Its inputs contain no scene format particular to VLABench, and it outputs gripper poses, so another arm would need its own inverse-kinematics solver. The task conventions of VLABench are in the planner's prompt. This may help transfer to new objects and robots, which we have not tested.

\section{Limitations}
\label{sec:limits}
\textbf{Planner.} The planner's prompt encodes how VLABench tasks are solved, for example that a painting is selected by pressing its button and that a picked toy is placed in the gift box. It also contains 18 plan lines copied from training episodes. A different benchmark would need its own examples and rules, which under this design means editing the prompt, with no retraining.

\textbf{Evaluation.} Perception assumes three fixed, calibrated cameras at the start state. The comparison in Table~\ref{tab:published} does not control for the inputs that other systems use, and we did not reproduce their numbers. Step ends are heuristics that can end a step early or never fire. Recovery reads grasp failures from the gripper state alone, and its two additions were measured together, not each alone. Everything is in simulation.

\section{Conclusion}
RageVLA\,2.0 calls a frontier model once to plan, locates objects with released perception models, and trains only a small controller to carry out the subtasks, with two training-free rules for recovery. It reaches \resPct{}\% on VLABench, with the largest gains on the tracks that need world knowledge, and \qwPct{}\% with an open-weights planner. Next we will work on thin objects and ambiguous instructions, and move the same interface to other benchmarks.

\appendices
\section{Per-task results}
Table~\ref{tab:pertask} gives the successes for every task family and track on the full test suite.

\begin{table}[h]
\centering
\caption{Successes per task and track with recovery (50 episodes per cell; insert flower has 10 in T2). Mahjong includes the unique-type variant and poker the $n$-th largest variant, both in T3.}
\label{tab:pertask}
\footnotesize
\setlength{\tabcolsep}{4pt}
\begin{tabular}{lrrrrrr}
\toprule
Task & T1 & T2 & T3 & T4 & T6 & Total \\
\midrule
add condiment & 37 & 33 & 29 & 24 & 38 & 161/250 \\
insert flower & 16 & 4 & 15 & 16 & 7 & 58/210 \\
select book & 43 & 20 & 45 & 43 & 40 & 191/250 \\
select chemistry tube & 32 & 23 & 31 & 35 & 29 & 150/250 \\
select drink & 41 & 40 & 33 & 31 & 35 & 180/250 \\
select fruit & 45 & 43 & 40 & 34 & 46 & 208/250 \\
select mahjong & 47 & 50 & 50 & 48 & 45 & 240/250 \\
select painting & 49 & 47 & 45 & 47 & 42 & 230/250 \\
select poker & 48 & 49 & 48 & 47 & 45 & 237/250 \\
select toy & 40 & 35 & 37 & 38 & 37 & 187/250 \\
\midrule
Total & 398 & 344 & 373 & 363 & 364 & 1{,}842/2{,}460 \\
\bottomrule
\end{tabular}
\end{table}

\section{Implementation details}
\label{app:impl}
Table~\ref{tab:objectives} lists the training objectives of Control DiT, grouped by the part of the model they supervise. Table~\ref{tab:recipe} lists the settings of the cited run.

\begin{table}[!t]
\centering
\caption{Training objectives of Control DiT. The perception objectives use exact simulator labels and train the label decoders; the action objectives train the action aligner and the DiT.}
\label{tab:objectives}
\footnotesize
\setlength{\tabcolsep}{3pt}
\begin{tabular}{L{1.9cm}L{5.4cm}}
\toprule
Group & Objectives \\
\midrule
Target & centre, patch, masks \\
Destination & centre, top height, half-size, masks \\
Held object & held or not, offset in the hand \\
Grasp geometry & half-extents, width, pad gaps, closing axis, wrist depth \\
Scene & nearest neighbour, clearance \\
Next event & next grasp or release pose (four candidates), event type, steps until the event, step done \\
Motion & flow-matching velocity of the 16-pose chunk, gripper command \\
\bottomrule
\end{tabular}
\end{table}

\begin{table}[t]
\centering
\caption{The cited recipe.}
\label{tab:recipe}
\footnotesize
\setlength{\tabcolsep}{3pt}
\begin{tabular}{L{2.3cm}L{5.2cm}}
\toprule
Part & Setting \\
\midrule
Planner & Gemini 4 Hydrogen, high thinking, high media resolution, temperature 0, structured JSON; start image rendered at 480\,px and sent at 960\,px; one call per episode, cached; fallback Gemini 3.8 Flash \\
Perception & three fixed calibrated cameras; Depth Anything 3 with poses; SAM 3 plus an open-vocabulary detector with generic prompts; IoU binding; CoTracker3 at 2\,Hz \\
Encoders & C-RADIOv4 (images), SigLIP 2 (words), both frozen \\
Controller & perception aligner 16 layers, action aligner 14 layers, DiT 6 blocks (56.7\,M in the blocks, 66\,M with modulation), width 768; 68 query tokens; 16 poses at 10\,Hz, 8 executed, 10 Euler steps \\
Subtask input & 32-entry step-kind embedding (dropped 30\%), words (dropped 10\%), two phrases, two positions in the gripper frame with log-normal error (median 1.2\,cm), hidden 15\% \\
Data & 27 sources (163{,}514 episodes, 12.8\,M rows) with fixed per-source weights \\
Optimiser & AdamW (0.9, 0.95), weight decay 0.05, clip 1, batch 128, peak learning rate $3\times10^{-4}$ (perception) and $1.5\times10^{-4}$ (action), EMA 0.9995, linear decay \\
Checkpoint & EMA at 6.4\,M of 8.85\,M scheduled rows, gate $g=0.10$, about 65 hours on one NVIDIA L40 (estimated from throughput) \\
Recovery & grounding: depth in the SAM 3 mask without the quality filters (4-pixel disc if the mask is empty or over 5\% of the image), robot pixels removed, 25th depth percentile, points within 3\,cm, median; grasp: empty close (closure at least 0.95 for 3 steps), lost object, 100-step timeout; re-issue after backing off 20\,cm, re-grasp after 10\,cm, two of each; step factor up to 8 at the joint speed limits from the first retry \\
Evaluation & no oracle parts, VLABench step budget, EMA weights, zero start noise, recovery on, one rollout per episode, 16 workers, GPU rendering \\
\bottomrule
\end{tabular}
\end{table}

\bibliographystyle{IEEEtran}
\bibliography{refs}

\end{document}